\documentclass[lettersize,journal]{IEEEtran}

\usepackage{graphicx}
\usepackage{multirow}
\usepackage{amsmath,amssymb,amsfonts}
\usepackage{amsthm}
\usepackage{xcolor}
\usepackage{textcomp}
\usepackage{booktabs}
\usepackage{tabularx}
\usepackage{longtable}
\usepackage{algorithm}
\usepackage{algorithmicx}
\usepackage{algpseudocode}
\usepackage{listings}
\usepackage{stfloats}
\usepackage{url}
\usepackage{xurl}
\usepackage{cite}

\title{Disentangling Persistence, Direction, and Environmental Change in Competitive Battle Royale: A Multiscale Analysis of Apex Legends}

\author{Minxing~Wang\textsuperscript{*}\kern-0.25em, Pavel~Braslavski, and Dmitry~I.~Ignatov%
\thanks{$^*$Corresponding author: M. Wang (e-mail: wangminxing581@gmail.com).}%
\thanks{M. Wang and D. I. Ignatov are with the Department of Computer Science, HSE University, Moscow 109028, Russia.}%
\thanks{P. Braslavski is with Ural Federal University, Yekaterinburg 620062, Russia, and HSE University.}}

\begin{document}

\maketitle

\begin{abstract}
In 20-team battle royale, contracting safe zones, terrain and attrition confound spatial metrics unless regional holding, directional repositioning and boundary motion are separated. From $3{,}218$ Apex Legends Global Series matches, we analyse $961$ Storm Point matches ($2{,}058{,}207$ valid $8$~s steps; $1{,}797{,}132$ ring-valid) and $143$ Olympus matches. We first build a ring-information-stratified reference surface of flow, engagement exposure, movement burden and conditional post-arrival condition, using build-period historical transition roles. Rank stability is high for exposure ($0.963$--$0.975$) and flow ($0.951$--$0.966$), moderate for movement burden and arrival HP, and weaker for death rate; observed destinations favour connectivity and lower movement burden over lower exposure or higher arrival HP. Using a $187.5/46.875$~m lattice, dual-null decomposition shows that regional persistence (parent $0.856$--$0.947$; child $0.630$--$0.798$; $96.5\%$ one-hop parent changes) is largely compositional ($86\%$--$90\%$ of Early-to-Late shifts), whereas inward movement carries an independent directional signal of $+0.077$ ($+0.246$ Endgame; Olympus $+0.080$; $+0.068$ under a correlated-random-walk null). An exact dynamic-reference decomposition shows that ring change ($+0.012$ total from $-0.010$ movement-only, $+0.029$ contraction and $-0.007$ translation) reverses movement-only gains in $31\%$--$40\%$ of closing steps. A $+32$~s landmark model associates transit exposure with subsequent squad elimination ($+0.81$~pp per $+10$ risk; destination $+1.13$~pp) beyond origin and destination. Persistence, directional intent and relative spatial improvement are therefore distinct measurement targets.
\end{abstract}


\section{Introduction}
\label{sec1}

In competitive battle royale, teams and their spatial reference environment change together. A team may move towards the current safe-zone centre while its relative position nevertheless worsens because the zone contracts or shifts. Likewise, a team may retain a coarse regional state while making substantial local adjustments. These observations make displacement, persistence and relative-position improvement distinct measurement targets rather than interchangeable descriptions of rotation.

Spatial telemetry has established the value of movement trails, replay aggregation and encounter events for analysing competitive play \cite{drachen2009spatial,drachen2013spatial,rioult2014mining,schubert2016encounter}. Battle-royale research includes individual trajectories and phase-based survival prediction \cite{port2025caldera,sagong2025hunter}, while Apex research has used observed spatial behaviour to differentiate player expertise \cite{leif2026expertise}. Team-level studies further connect movement, coordination and spatial metrics with performance \cite{drachen2014skill,ahmad2019team,habaraduwa2025coordination,hojaji2026team}. Unlike fixed-arena esports, 20-team, 60-player battle-royale matches combine a contracting safe zone, changing survivor density and heterogeneous terrain. Before modelling multi-team strategic interactions or forecasting outcomes, analysts must separate tactical signals from artefacts of step length, spatial discretisation and boundary motion. The unresolved problem is therefore not whether spatial behaviour can be measured, but how to interpret measurements when all three change together.

Rather than treating spatial telemetry as three independent analyses, we organise our framework around a single empirical pipeline anchored by an environment-referenced baseline. First, Empirical Reference Surface (Section~\ref{sec3}): before evaluating movement decisions, we construct a ring-information-stratified profile $V(p,c)=[\text{Flow}(p,c),\text{Risk}(p,c),\text{Cost}(p,c),\text{Arrival}(p,c)]$ and build-period historical transition roles across 187.5~m parent regions. Explicitly framed as observed empirical profiles rather than intrinsic terrain utilities, this surface preserves multidimensional trade-offs and provides out-of-sample reference strata for subsequent behaviour. Second, Core Multiscale and Dynamic Decomposition (Sections~\ref{sec4}--\ref{sec5}): using a supported 46.875~m child lattice nested within 187.5~m parents, we separate regional holding from local adjustment, isolate within-class directional excess via state-composition and matched-step rotation nulls, and apply an exact endpoint decomposition to separate team movement from safe-zone contraction and translation. Third, Downstream Conditional Validation (Section~\ref{sec6}): to test whether intermediate movement exposure carries survival signal beyond static endpoints, an origin--transit--destination landmark model links sampled path exposure to subsequent squad elimination.

The central thesis of this work is that persistence, directional intent, and relative spatial improvement are non-equivalent: favourable reference profiles do not produce uniform value-maximising destination choices, regional holding conceals substantial local adjustment, and inward movement does not guarantee improvement relative to a contracting safe zone.

By unifying these measurements across 961 Storm Point matches and replicating the multiscale directional findings on 143 Olympus matches, this study provides a battle-royale-specific baseline that separates tactical repositioning from artefacts of step length, spatial discretisation, and boundary motion.

\begin{figure}[!t]
\centering
\includegraphics[width=.78\columnwidth]{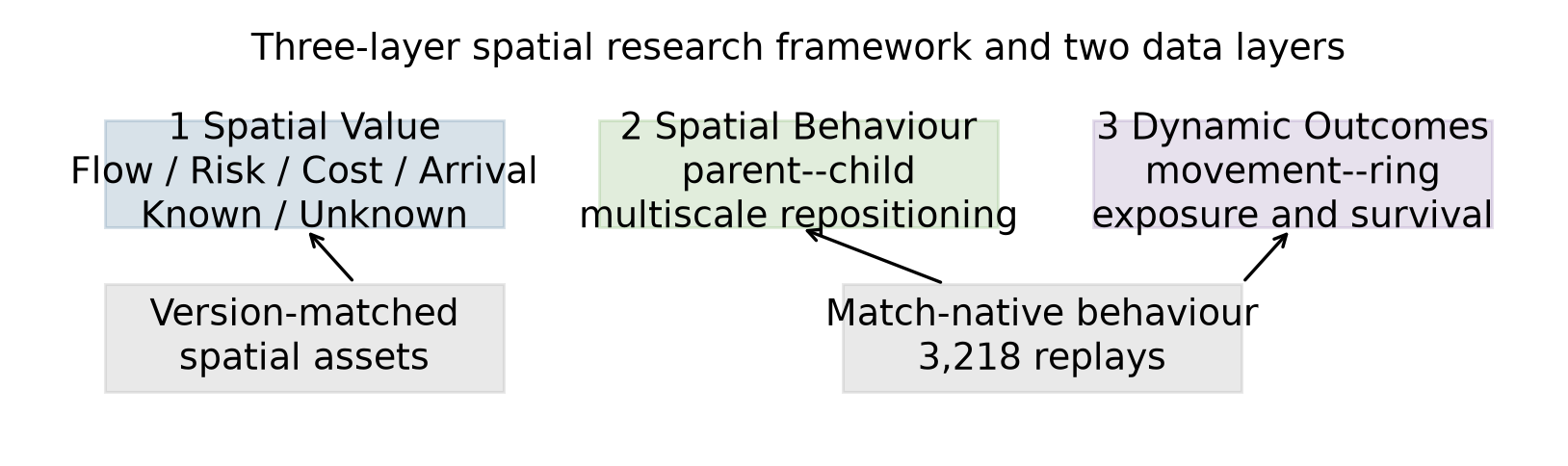}
\caption{Framework linking the core multiscale movement analysis to two supporting modules: an empirical spatial-value reference and a downstream exposure analysis. Match-native behaviour supports team transitions; version-matched assets provide map geometry. Modules are linked through historical-transition-role stratification (Section~\ref{subsec5-roles}) and closing-state destination checks (Section~\ref{subsec5-1}).}
\label{fig:framework}
\end{figure}

\section{Related Work}
\label{sec:related}

\subsection{Apex and battle-royale spatial behaviour}

Spatial telemetry, movement trails and replay aggregation provide established foundations for analysing competitive play \cite{drachen2009spatial,drachen2013spatial,rioult2014mining,schubert2016encounter}.

In Apex Legends, Leif et al.~\cite{leif2026expertise} use recorded play from 102 players and BOM-Proxemics to assess spatial positioning, realisation, appropriation and interactivity as indicators of expertise. The closest battle-royale trajectory study is the Caldera analysis by Port et al.~\cite{port2025caldera}, which examines individual movement and path kinematics, while Sagong et al.~\cite{sagong2025hunter} use phase-dependent behavioural scores for real-time survival prediction in PUBG. These works establish spatial behaviour as an existing research object. Our distinction is team-level process analysis: multiscale persistence, directional movement and relative-position change under a dynamic safe zone.

\subsection{Team coordination and spatial performance metrics}

Team-level research connects zone changes, within-team distances and movement synchrony with skill and performance \cite{drachen2014skill,ahmad2019team,habaraduwa2025coordination}. Collective metrics also describe team configuration and ball possession in Rocket League \cite{bonny2022collective}. More recently, Hojaji et al.~\cite{hojaji2026team} analyse more than 52,000 League of Legends matches through team movement, rotation, split, vision and communication measures. A systematic review of 92 esports-team studies identifies team action processes and high-resolution digital traces as important research opportunities \cite{raetze2025teams}. These studies motivate our team-level unit of analysis, but do not separate persistence produced by step length and spatial discretisation from directional movement relative to a changing environment.

\subsection{Spatial networks, dynamic measurement and event history}

Spatial-network research distinguishes geometric embedding from topological connectivity \cite{barthelemy2011spatial}. Mobility research likewise separates short- and long-range movement and individual from population-level patterns \cite{barbosa2018mobility}. We draw on these concepts as measurement frameworks rather than assuming that esports teams follow empirical human-mobility laws. Displacement, boundary crossing and cumulative transitions capture different aspects of movement. A matched-step rotation null makes this distinction operational: if randomising direction at a fixed step length reproduces a transition rate, that rate is compatible with the lattice and step-length structure rather than requiring a directional explanation.

Event-history analysis provides the risk-set perspective for departure and subsequent death \cite{andersen1982counting}. Competing events and informative truncation require explicit treatment rather than success-only samples \cite{fine1999competing,cole2008ipcw}. Because the telemetry is observational, these models characterise exposure rather than causal route effects.

\section{Data and Observability}
\label{sec2}

\subsection{Replay corpus and canonicalisation}
\label{subsec2-1}

The corpus contains 3,220 match directories and 3,218 unique matches after canonicalisation by match identifier removes two duplicate groups. It spans 15 map identifiers and 46 builds, with state snapshots, event and combat records, ring timelines and metadata across all 11 file types. Analyses use this canonical corpus, with detailed spatial modelling on Storm Point; entity-level facility snapshots remain unavailable.

Ring timelines are reconstructed for 18,920 stages and 375,917 team-stage records.

\begin{table*}[!t]
\caption{Module populations and statistical units. Build and confirm are chronological whole-match partitions; one confirm match lacks valid state input and one is a canonical duplicate, leaving 721 build and 240 confirm matches.}
\label{tab:data}
\centering
\scriptsize
\setlength{\tabcolsep}{4pt}
\begin{tabularx}{\textwidth}{@{}lXX@{}}
\toprule
Module & Cohort and statistical units & Analysis role \\
\midrule
Full replay corpus & 3,218 unique matches; 15 map identifiers and 46 builds; 11/11 file types & Event, combat and ring-timeline analysis \\
Deep Storm Point (SP) behaviour & 961 matches; 2,058,207 valid 8 s steps; 1,797,132 ring-valid steps & Multiscale persistence, movement and null models \\
Parent--child network & 1,966 supported child nodes; 65,390 directed edges & Regional holding and local adjustment \\
Departure and destination & 167,538 intervals; 6,482 hazard-eligible departures; 6,810 departure spells, 6,075 arrivals (5,845 non-final) & Phase hazards and selective destination alignment \\
Main SP risk model & 461,832 32 s transitions (fixed elimination) & Sampled transit and destination exposure \\
Three-segment complete case & 402,146 stage-known transitions & Origin--transit--destination decomposition \\
SP + Olympus source layer & 513,110 transitions & Cross-map robustness and source coverage \\
\bottomrule
\end{tabularx}
\end{table*} Reveal, start of closing and finish of closing are kept separate. Final finishes are censored by terminal events (51,151 team-stage rows), while 1,160 non-final rows lack a finish. Intermediate gaps in E-District and World's Edge HU (map-version HU) use map/build-stratified timing rather than pooled interpolation.

\subsection{Two data layers}
\label{subsec2-2}

We distinguish two layers throughout. Match-native behaviour (positions, health, movement, damage, engagements and ring state) is usable for every match, with distances normalised within each map. Version-matched spatial assets (basemaps, facility layers, 3D geometry and parent topology) are admitted only where map/build correspondence is verified. Historical builds without that correspondence are excluded from asset projection. Registration across the six base maps yields median residuals of 1.52--1.66 px in 16,384-pixel space with independent facility-type anchors, establishing alignment for the registered assets; historical replay geometry is evaluated separately through map/build correspondence.

\noindent Distance units. Replay coordinates are converted to project metres using the registered scale factor of 0.625. All absolute distances and speeds reported in the text, tables and figure axes are expressed in metres and metres per second; ratios and dimensionless quantities are unaffected.

Facility evidence varies by layer. Care packages have direct coordinates, ring trajectories are observed through ring events, respawn beacons have usage-event evidence, and replicators or vault keys have indirect evidence. The remaining 27 of 34 layer types lack direct replay evidence, so facility candidates provide static spatial context rather than per-match availability.

\subsection{Module populations}
\label{subsec2-3}

Each module uses the cohort and statistical unit appropriate to its question. Build and confirm are chronological whole-match partitions based on match start timestamp: the SP assignments contain 721 build and 242 confirm assignments; one lacks state input and one is a duplicate, leaving 240 confirm matches. Build matches span 20 January 2024 to 20 April 2026, and confirm matches span 2 May to 2 November 2026. Table~\ref{tab:data} summarises the resulting analysis populations.

\subsection{Information states and censoring}
\label{subsec2-4}

Known/Unknown states are determined per decision time from ring-publication timestamps: the next ring is known once the current stage has finished closing, or at match start for stage 0. All 118,775 historical decision records used to verify this rule fall after publication (median 84 seconds later), providing a Known-ring reference layer. Unknown decisions are resampled from the pre-reveal window between the start and finish of the current closing. Final-stage analysis uses the observed terminal sequence of closing, departure, elimination and match end. Known/Unknown is therefore a public broadcast stratum, not private squad knowledge: Controller-class Ring Console scans can reveal the next ring earlier and are unobserved here, so they remain within-stratum heterogeneity.

\section{Spatial Representation and Value Construction}
\label{sec3}

This section constructs the empirical reference used to interpret the movement results in Section~\ref{sec5}.

\subsection{Parent topology and spatial roles}
\label{subsec:roles}
\label{subsec3-1}

Spatial units are 187.5 m parent regions, with a 256-pixel auxiliary grid for finer movement description. Two independent quantities are kept apart: connectivity breadth, the number of unique parent neighbours, and flow strength, the weighted count of observed transitions. Roles are historical transition labels (Build-period transition roles): \textsc{Stable} (high stay share and few exits), \textsc{Relay} (many exits and low stay), \textsc{High-Flow} (high out-flow), \textsc{Mixed} (intermediate or overlapping profiles), and \textsc{Unclassified}. Risk is overlaid independently as low, elevated, high or unknown, preventing the same evidence from both defining and validating a role.

\subsection{Supported child lattice and navigation geometry}
\label{subsec3-child}

The child layer subdivides each 187.5 m parent into at most $4\times4$ cells of 46.875 m and retains only cells with replay support. Of the $143\times16=2{,}288$ potential cells, 1,966 (85.9\%) are observed; unsupported cells remain absent rather than being imputed. The resulting support map captures where fine-grained behaviour is actually measured.

The two layers serve complementary purposes. Parent persistence describes regional holding and supports the value profile and network analysis, while child persistence reveals adjustment within those persistent regions. A 46.875 m cell provides the measurement scale: the median 8-second team-centroid displacement (including holding and stationary frames) is 8.9 m, less than one fifth of a cell, and 12.1\% of steps cross at least one cell. Figure~\ref{fig:childsupport} maps this observed support; auxiliary navigation-graph snapping is documented in the supplementary release upon publication.

\begin{figure}[!t]
\centering
\includegraphics[width=.64\columnwidth]{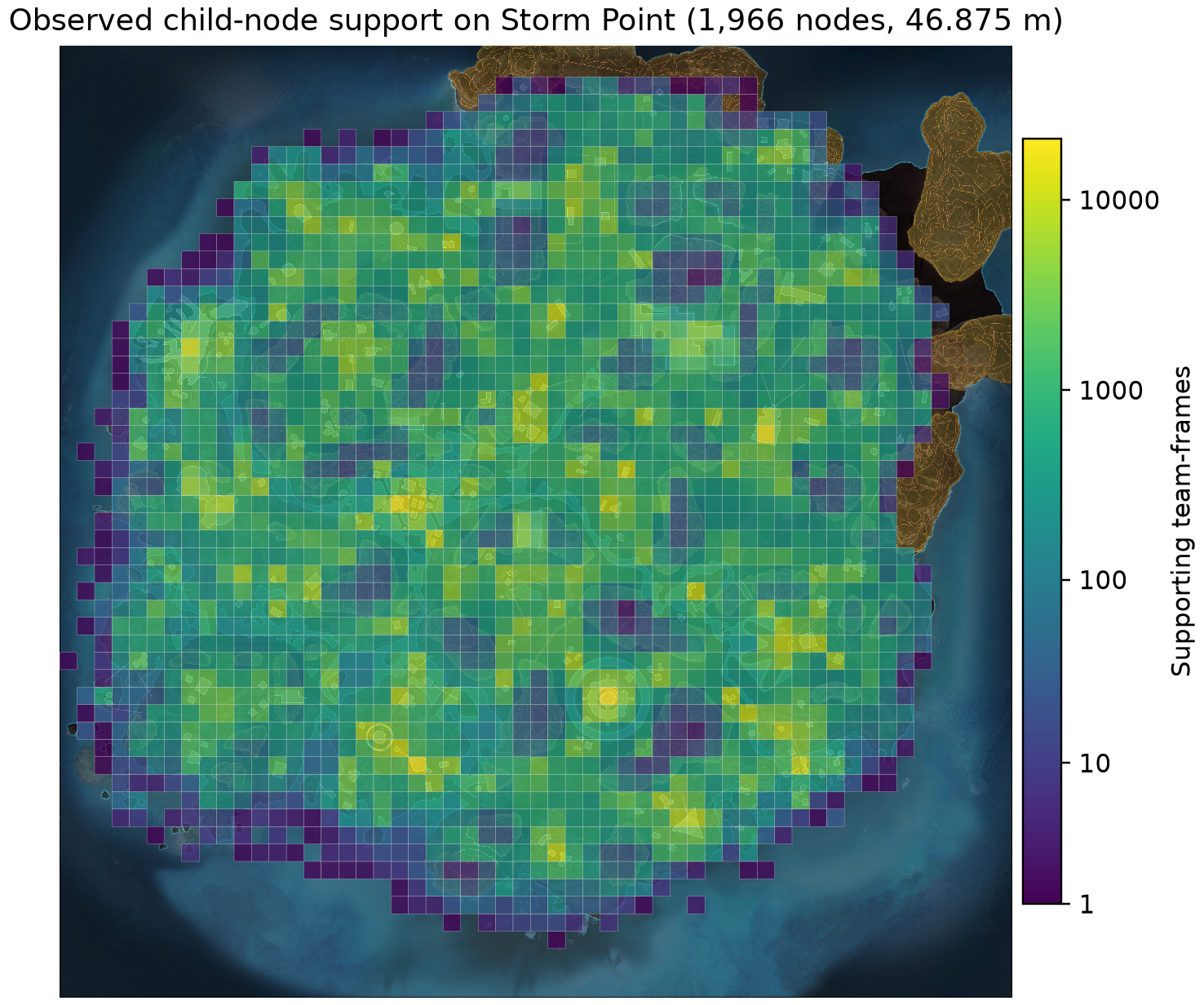}
\caption{Observed 46.875 m child-node support on Storm Point. Colour is the number of supporting team-frames (log scale). The 1,966 observed children define the supported analysis lattice.}
\label{fig:childsupport}
\end{figure}

\begin{figure*}[!t]
\centering
\includegraphics[width=.89\textwidth]{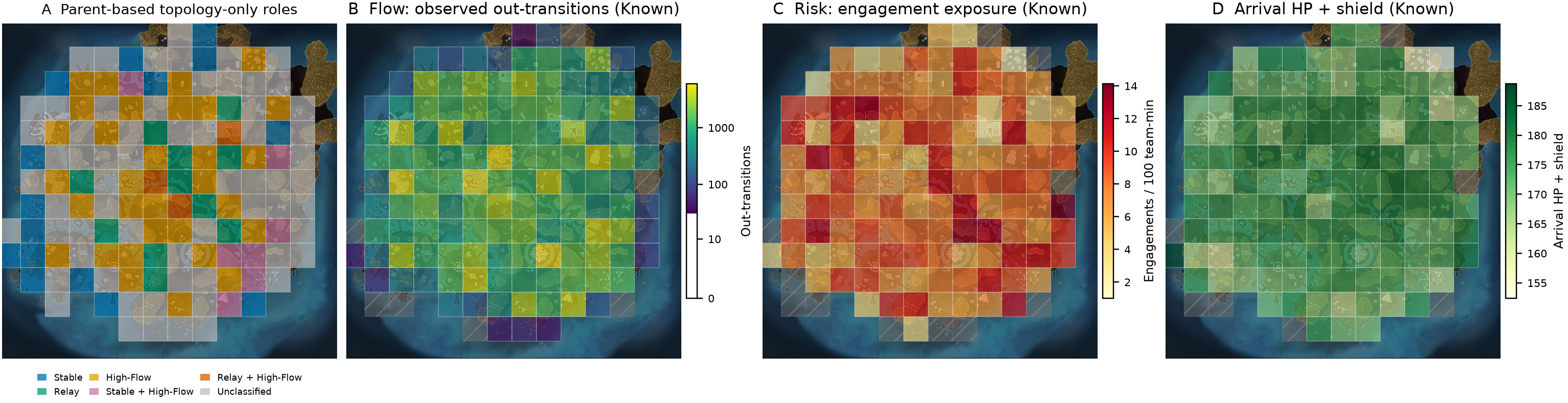}
\caption{Parent-based spatial representation and conditional value atlas for Storm Point. (A) Historical transition roles; (B) observed out-transitions (log1p colour, raw-count ticks); (C) engagement exposure per 100 team-minutes; (D) arrival HP+shield. Grey hatching: missing values or $n<30$ build decisions; no spatial interpolation.}
\label{fig:atlas}
\end{figure*}

\subsection{Descriptive spatial value reference profile}
\label{subsec3-2}

For each parent $p$ and information condition $c$, $V(p,c)=[Flow(p,c),Risk(p,c),Cost(p,c),Arrival(p,c)]$ forms a multidimensional descriptive profile. Figure~\ref{fig:atlas} shows the atlas; grey hatching marks missing values or $n<30$ build decisions. Flow, engagement exposure (Risk), movement burden (Cost) and conditional post-arrival condition (Arrival) are observed quantities, not intrinsic terrain attributes; $V(p,c)$ is therefore a descriptive empirical profile, not a utility function. Cost is anchored on observed displacement, so its destination gradient partly overlaps distance decay rather than isolating terrain resistance. Build-period replay observations provide empirical estimates, while the confirm period supplies realised outcomes for transfer evaluation. We evaluate spatial value through its construction, build-to-confirm rank transfer and alignment with observed destinations (Section~\ref{subsec5-1}), preserving the trade-offs among dimensions rather than imposing a single utility score.

\begin{table*}[!t]
\caption{Operationalisation of the descriptive spatial value profile. Cost is an observed movement burden, not an intrinsic terrain attribute; indicators are retained separately.}
\label{tab:operationalisation}
\centering
\scriptsize
\setlength{\tabcolsep}{2pt}
\begin{tabularx}{\textwidth}{@{}lXXX@{}}
\toprule
Dimension & Raw indicators and unit & Aggregation & Direction / support \\
\midrule
Flow & out-decision count; unique in/out neighbours & per parent-condition; no composite weighting & higher connectivity/flow; flow/degree transfer strong \\
Risk & footprint-weighted engagements per 100 team-min; process damage retained separately & build-cell exposure $\geq20$ team-min; parent mean of available origin cells & lower exposure; risk transfer strong \\
Movement burden & observed 32 s world-coordinate displacement sum; outside frames; process damage & parent means; registered scale conversion; indicators separate & lower movement burden; observed-displacement transfer moderate/strong \\
Arrival & HP+shield at +32 s; death and new damage retained separately & parent mean over available arrivals & higher HP; HP moderate, death-rate transfer weaker \\
\bottomrule
\end{tabularx}
\end{table*}

Table~\ref{tab:transfer} reports build-to-confirm rank transfer: high for risk and flow, moderate for movement burden and arrival HP, and weaker for death rate.

\begin{table}[!t]
\caption{Build-to-confirm rank transfer of the four value dimensions. Spearman $\rho$ between build-period estimates and confirm-period realisations at parent level.}
\label{tab:transfer}
\centering
\scriptsize
\setlength{\tabcolsep}{2.5pt}
\begin{tabularx}{\columnwidth}{@{}ll@{}}
\toprule
Dimension & Transfer $\rho$ (Known / Unknown) \\
\midrule
Risk & 0.963 / 0.975 \\
Cost & 0.778 / 0.819 \\
Arrival HP & 0.750 / 0.720 \\
Death rate & 0.465 / 0.550 \\
Flow (out-transitions) & 0.966 / 0.951 \\
Flow (unique neighbours) & 0.901 / 0.853 \\
\bottomrule
\end{tabularx}
\end{table}

Having established this ring-stratified empirical surface and build-period transition roles as our reference baseline, we next examine how teams actually navigate and hold positions across scales when the safe zone itself evolves.

\section{Ring-cycle and Movement Dynamics}
\label{sec4}

\subsection{Current-ring versus next-ring direction alignment}
\label{subsec4-1}

We compare mean movement directions during the 32 seconds before and after ring revelation, using both the current centre and the eventual next-ring target. The latter is the final safe-zone centre of stage $s+1$, used only as a post-hoc reference.

Across 45,719 team-reveal events, current-centre alignment rises from 0.083 to 0.134 ($+0.051$, 95\% game-cluster CI $[0.043,0.060]$), while next-target alignment rises from 0.106 to 0.166 ($+0.060$, 95\% CI $[0.051,0.069]$). The difference between these changes is only $+0.0089$ ($[0.0022,0.0161]$). Most directional change is therefore compatible with general movement towards the current ring; the next-ring-specific component is small and motivates the current-ring and matched-step analyses in Section~\ref{sec5}.

\subsection{Departure hazard by ring phase}
\label{subsec4-2}

Departure is defined as leaving a parent occupied for at least three frames with two consecutive 8-second steps above a speed threshold. Death in transit and match end remain in the risk set, so the analysis does not require successful arrival. Phase-aware clocks measure the time since the previous stage finished closing, $\tau_{\mathrm{safe}}$, and the time until the current stage starts closing, $\tau_{\mathrm{shrink}}$.

We fit a discrete-time logistic hazard model, $\operatorname{logit}P(D_{it}=1)=\beta_{\mathrm{phase}}+\beta_{\tau}\tau_i+\boldsymbol\beta^\top X_{it}+\boldsymbol\gamma_{\mathrm{stage}}$, where $X$ contains origin HP, alive count, ring distance and origin risk. Confidence intervals use game-clustered covariance.

After controlling origin HP, alive count, ring distance, origin risk and stage, departure hazard during shrinkage is higher than after closure: OR $=2.53$, 95\% CI $[2.19,2.92]$ (167,538 intervals, 6,482 hazard-eligible departures). The corresponding empirical hazards are 5.71\% versus 2.20\% per 8 seconds. This is a pronounced phase contrast in departure timing.

\subsection{Arrival and post-arrival outcomes}
\label{subsec4-3}

Of the 6,810 departure spells (6,482 with complete hazard covariates), arrival is confirmed for 6,075 (89.2\%); 646 (9.5\%) die in transit and 89 (1.3\%) reach match end without arrival. Median transit is 8 seconds, indicating predominantly short, adjacent-parent moves. Arrival median HP+Shield is 175.0 and 97.0\% of arrivals are inside the ring. Survival measured from the confirmed arrival timestamp declines from 93.3\% at +8 s to 86.5\% at +16 s and 76.5\% at +32 s, and is 42.6\% in the final ring. Arrival rates are 90.0\% outside the final ring and 73.2\% in it, with match-end truncation accounting for much of the latter difference (48 of 314).

\section{Ring-conditioned Multiscale Repositioning}
\label{sec5}

This section is the core of the paper: it asks how teams retain and change position across scales while the safe zone contracts and translates.

\subsection{Destination alignment within an observed-supported candidate set}
\label{subsec5-1}

\begin{figure*}[!t]
\centering
\includegraphics[width=.43\textwidth]{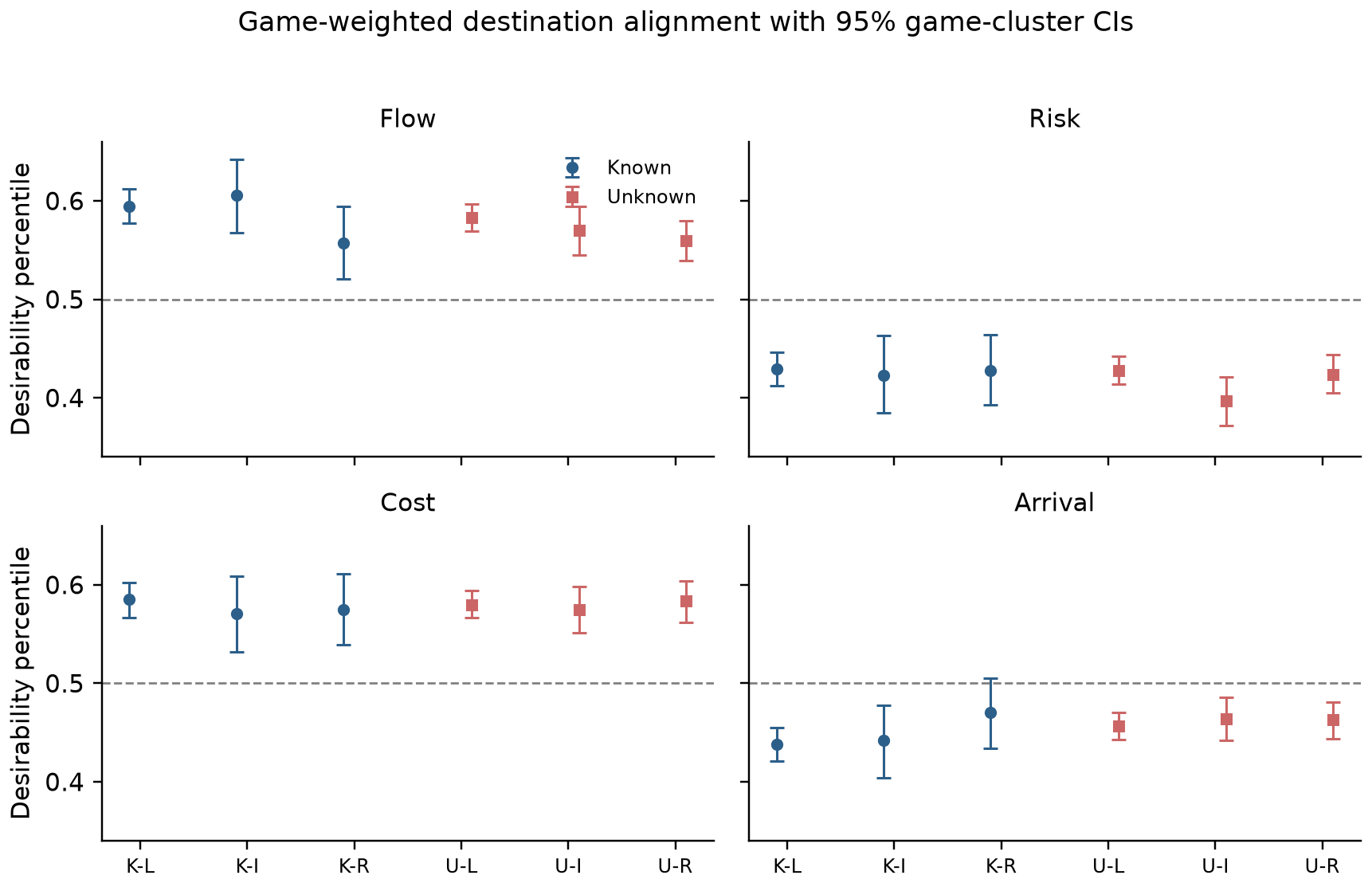}
\vspace{3pt}
\includegraphics[width=.43\textwidth]{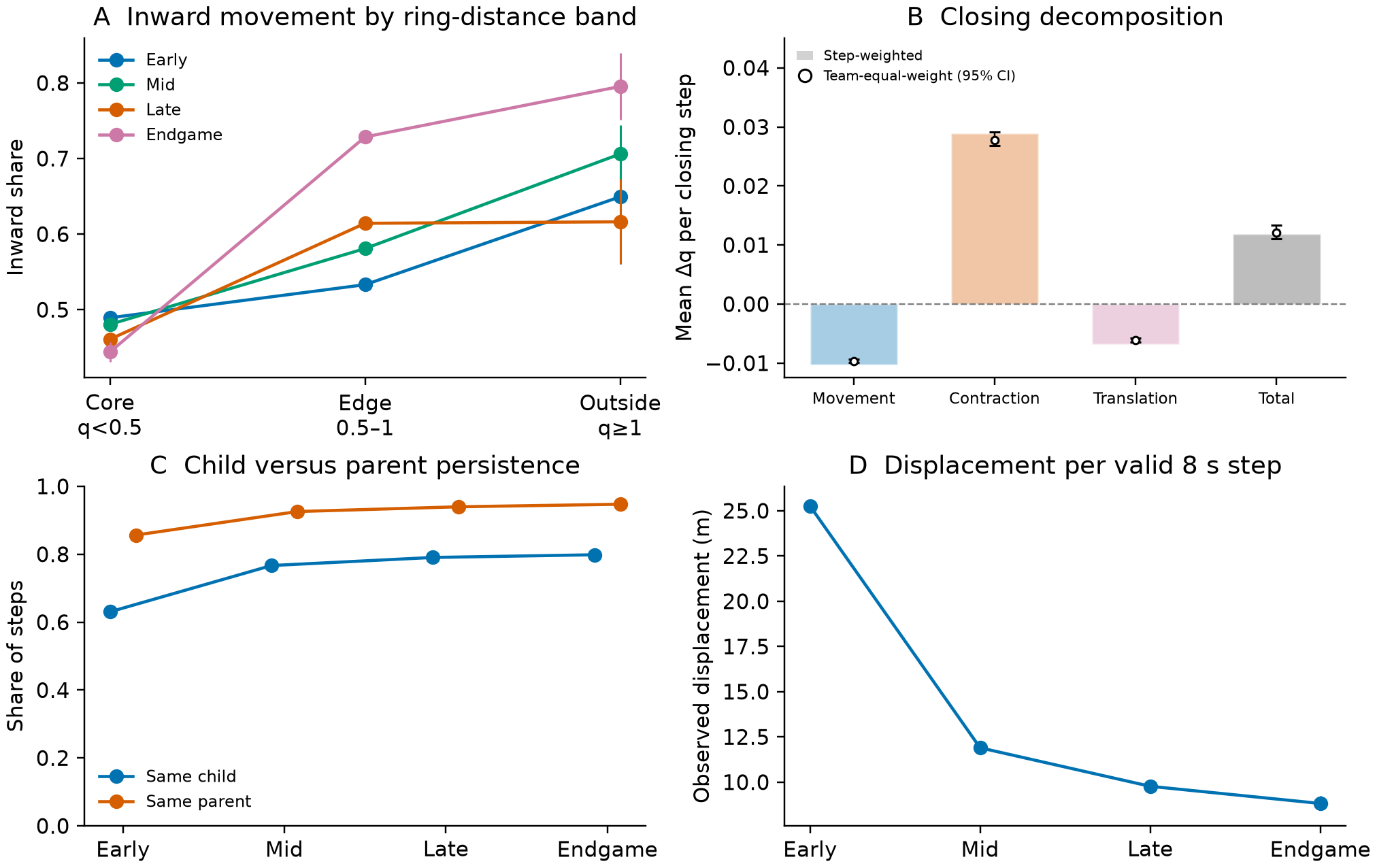}
\caption{Destination alignment and ring-conditioned movement. (A) Game-weighted destination desirability percentiles with 95\% game-cluster intervals (Storm Point, non-final); K/U = Known/Unknown, L/I/R = Local/Intermediate/Regional; each game contributes equally; random-candidate baseline 0.5. (B) Ring-valid inward share by band, closing decomposition, same-child/same-parent persistence, and 8~s displacement.}
\label{fig:destination}
\end{figure*}

We compare each confirmed destination with an observed-supported candidate set: parents seen as destinations from the same origin in the build period. This historical support set covers 6,040 of 6,075 arrivals, while the pooled non-final analysis contains 5,845 confirmed arrivals. It describes destinations observed under comparable conditions rather than the complete tactical choice set. The build value surface supplies the desirability direction. For an arrival, the candidate set $\mathcal{C}$ is the set of parents observed as destinations from the same origin during the build period under the same information condition, excluding the origin itself. The destination percentile is $(N_{<}+0.5N_{=})/|\mathcal{C}|$ for higher-is-better dimensions, with the inequalities reversed for Risk and Cost; a uniformly random draw from $\mathcal{C}$ has expected percentile 0.5, the null used in Table~\ref{tab:destination} and Figure~\ref{fig:destination}. A second, speed-bounded candidate set (build P95 endpoint speed 13.26 m/s over 64 s, geometric radius 848.5 m) has mean size 22.1 versus 32.9 for observed-supported sets, with Jaccard 0.563; 99.1\% of destinations lie inside it.

The resulting pattern is selective alignment: Flow is 0.555--0.604 and Cost 0.569--0.590, above the random baseline, whereas Risk and Arrival desirability are 0.386--0.425 and 0.442--0.472, below it. Destinations therefore favour connectivity and lower movement cost without correspondingly favouring lower exposure or higher arrival quality. The neighbour-only baseline is almost identical (difference $\le 0.05$), so this asymmetry is not explained by local topology alone. Consistent with the strong build-to-confirm flow transfer in Table~\ref{tab:transfer} ($\rho\approx0.95$), using the build-period flow surface here tests whether realised destinations remain aligned with historical traffic hubs.

\begin{table}[!t]
\caption{Event-weighted destination desirability percentiles by condition and displacement scale (non-final). Risk and Cost are reversed before percentile calculation, so a higher value is more desirable on every dimension. Random baseline = 0.5.}
\label{tab:destination}
\centering
\scriptsize
\setlength{\tabcolsep}{2.5pt}
\begin{tabularx}{\columnwidth}{@{}llrrrrr@{}}
\toprule
Condition & Scale & n & Flow & Risk & Cost & Arrival \\
\midrule
Known & Local & 1,286 & 0.587 & 0.424 & 0.590 & 0.442 \\
Known & Intermediate & 210 & 0.604 & 0.420 & 0.569 & 0.446 \\
Known & Regional & 251 & 0.555 & 0.424 & 0.576 & 0.469 \\
Unknown & Local & 2,612 & 0.573 & 0.416 & 0.572 & 0.457 \\
Unknown & Intermediate & 561 & 0.570 & 0.386 & 0.571 & 0.458 \\
Unknown & Regional & 925 & 0.555 & 0.425 & 0.571 & 0.472 \\
\bottomrule
\end{tabularx}
\end{table}

Figure~\ref{fig:destination} reports the game-weighted estimand, averaging per-game means and bootstrapping games, whereas Table~\ref{tab:destination} reports event-weighted estimates. The same four directions persist, with absolute deviations of 0.03--0.10; 23 of 24 game-cluster intervals exclude 0.5, the exception being Known Regional Arrival. The selective-alignment pattern therefore does not depend on a particular weighting scheme.

Dropping the top five destination parents moves all four dimensions toward 0.5 without reversing them, while dropping the top five games changes almost nothing. High-frequency parents therefore contribute to the deviations but do not create them. The pattern is small in magnitude yet consistent: teams favour connectivity and lower movement cost while accepting greater exposure and lower arrival quality, rather than uniformly maximising every dimension.

Stratifying the 5,814 complete arrivals (of 5,845) by departure ring state leaves this trade-off intact: relative to post-close departures, shrinking departures differ by only $-0.016$ in Flow [$-0.032$, $-0.001$], $-0.010$ in Risk [$-0.025$, $+0.005$] and $-0.013$ in Cost [$-0.029$, $+0.003$]; within shrinking, shorter time to shrink is associated with slightly higher Risk desirability ($+0.018$ [$+0.001$, $+0.034$]). The pattern is therefore a structural routing preference, not a response to closing pressure.

\subsection{Displacement scale and topology}
\label{subsec5-2}

Displacement labels are descriptive distance groups: Local $<265$ m, Intermediate 265--375 m and Regional $\ge 375$ m. Physical displacement and topological complexity differ: 96.7\% of destinations are direct parent neighbours, and 87\% of final-ring arrivals are Local; a long move can still be one hop, and a short move can cross a boundary.

\subsection{Parent persistence and cumulative transitions}
\label{subsec5-3}

Across the 2,058,207 valid 8-second steps, 87.3\% keep the same parent, 12.3\% move one parent hop, and 0.4\% cross more than one hop. On ring-valid steps, same-parent persistence rises from 0.856 (Early) to 0.947 (Endgame), one-hop transitions fall from 0.136 to 0.053, and multi-hop transitions remain $\le 0.005$ throughout. Over 32/64/96 s, the share reaching at least two grid hops is 5.2/16.6/26.4\% in Early and 0.6/1.1/1.5\% in Mid; repeated local transitions therefore accumulate into regional movement early in a match.

\subsection{Ring-conditioned child network}
\label{subsec5-child}

The child layer turns parent-internal adjustment into an explicit network. A child node is a supported 46.875 m cell, and a directed edge is an observed 8-second transition between two child cells, retaining phase and closing state. The 961 canonical matches yield 1,966 child nodes and 65,390 unique directed edges, of which 1,877 are self-loops. Stratification by phase and closing produces 126,115 edge-condition records because the same child pair can recur under different conditions. Edge support is long-tailed: 46.85\% of unique edges occur in only one game, while edges shared by build and confirm carry 96.98\% of all steps (supplementary release upon publication).

Table~\ref{tab:m1} reports ring-valid persistence and conditional transition scale. Same-child persistence rises from 0.630 to 0.798, while same-parent persistence rises from 0.856 to 0.947. Their difference captures parent-internal adjustment: in Early play, 22.6 percentage points of otherwise parent-stable steps change 46.875 m child; in Endgame the difference is 14.9 points. The child layer therefore resolves what regional persistence contains rather than simply reproducing it.

Ring-conditioned claims use the 1,797,132 ring-valid steps; the all-valid Early share is lower (0.611) because pre-reveal steps contain more movement. The 46.875 m scale is the pre-specified main scale; 62.5/93.75 m and origin-shift sensitivities are documented in the supplementary release upon publication.

\subsection{Conditional transition scale and regional anchoring}
\label{subsec5-anchor}

The persistence table answers whether a team changes parent, not how far. Table~\ref{tab:m1} separates the two: same-parent holding is 0.856--0.947, and conditional on a parent change 96.1\%--98.8\% of steps move to an adjacent parent while only 1.2\%--3.9\% cross more than one. Because parent changes are rare, one-hop steps are only 13.8\% of all ring-valid steps in Early and 5.2\% in Endgame (multi-hop $\le0.6\%$), so a high conditional one-hop share does not imply that most steps are one-hop. Game-cluster 95\% CIs: same-parent [0.874, 0.877], conditional one-hop [0.963, 0.966].

\begin{table*}[!t]
\caption{Multiscale persistence and parent-transition scale on ring-valid 8~s steps. $n$ counts all ring-valid steps; $n_{\mathrm{mov}}$ counts moving steps with positive displacement and at least one accepted rotation. Conditional hop columns use cross-parent steps as the denominator; the final column uses all ring-valid steps. Inward uses $n_{\mathrm{mov}}$. Overall values are step-weighted means of the phase rows.}
\label{tab:m1}
\centering
\scriptsize
\setlength{\tabcolsep}{4pt}
\begin{tabularx}{\textwidth}{@{}lrrrrrrrr@{}}
\toprule
Phase & $n$ & $n_{\mathrm{mov}}$ & Same child & Same parent & Inward & 1-hop $\mid$ cross & $>$1-hop $\mid$ cross & 1-hop (all) \\
\midrule
Early & 1{,}329{,}230 & 1{,}245{,}545 & 0.630 & 0.856 & 0.554 & 0.961 & 0.039 & 0.138 \\
Mid & 355{,}826 & 341{,}670 & 0.767 & 0.926 & 0.578 & 0.982 & 0.018 & 0.073 \\
Late & 84{,}392 & 81{,}041 & 0.791 & 0.940 & 0.607 & 0.986 & 0.014 & 0.059 \\
Endgame & 27{,}684 & 26{,}955 & 0.798 & 0.947 & 0.691 & 0.988 & 0.012 & 0.052 \\
Overall & 1{,}797{,}132 & 1{,}695{,}211 & --- & 0.875 & 0.564 & 0.965 & 0.035 & 0.120 \\
\bottomrule
\end{tabularx}
\end{table*}

\begin{figure*}[!t]
\centering
\includegraphics[width=.60\textwidth]{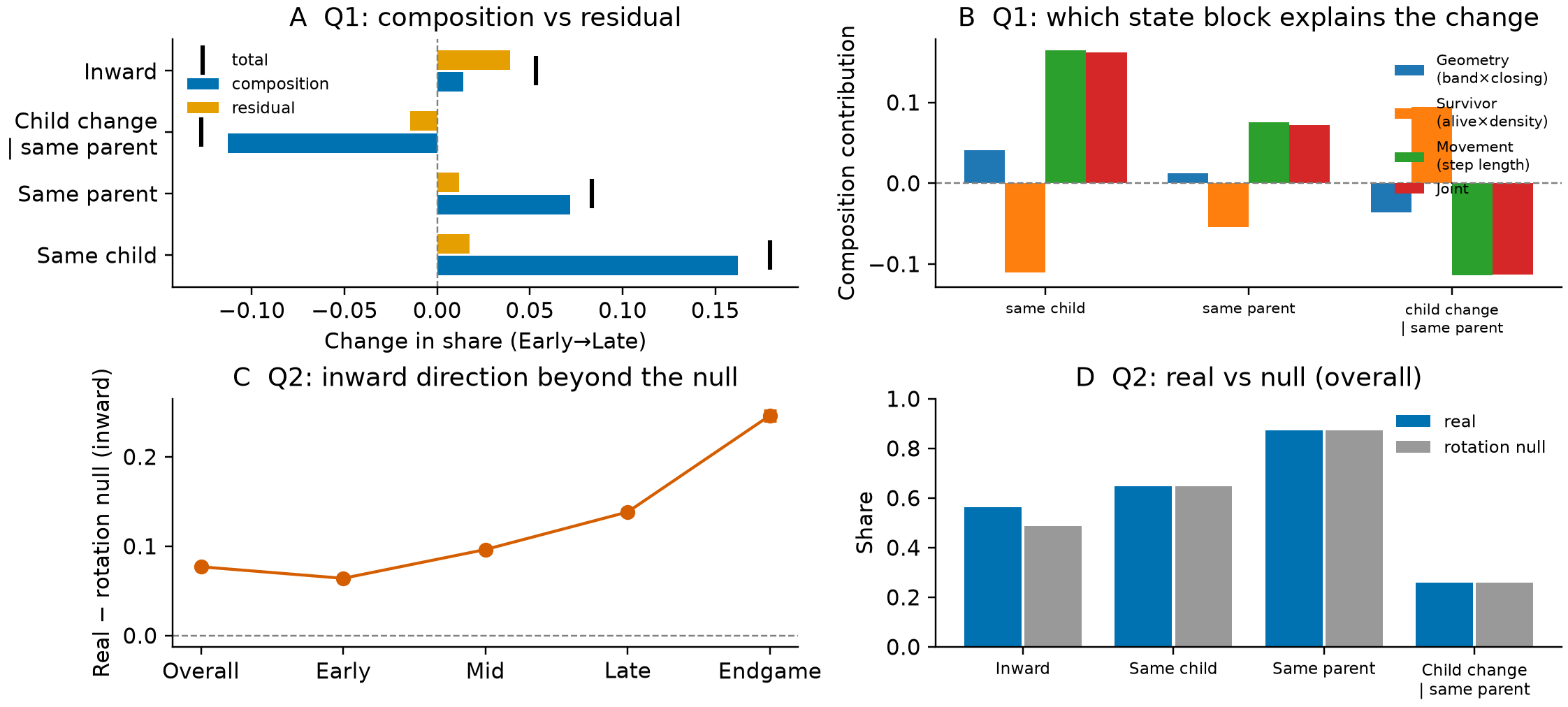}
\caption{Matched-step null comparisons. (A) Early-to-Late change decomposed into state composition and residual; (B) composition contribution by state block; (C) inward real-minus-null by phase; (D) real versus rotation null for four outcomes. Persistence is largely compositional and step-length driven; inward direction is the only outcome that exceeds the null.}
\label{fig:null}
\end{figure*}

Table~\ref{tab:m1} uses the moving denominator for Inward. The four phase values weight by $n_{\mathrm{mov}}$ to the Overall value (0.564); using all 1{,}797{,}132 ring-valid steps would instead give 0.532, because the 1{,}695{,}211 moving steps with at least one accepted rotation exclude 101{,}786 zero-displacement steps and 135 moving steps without an accepted rotation. The moving denominator is also the one used by the rotation null and the composition decomposition below, so the table, Table~\ref{tab:null} and Figure~\ref{fig:null} share one estimand.

\subsection{Ring distance, closing and movement-only change}
\label{subsec5-ring}

For every ring-valid step we compute $q_0=\lVert x_0-c_t\rVert/r_t$, $q_1=\lVert x_1-c_t\rVert/r_t$ and $\Delta q=q_1-q_0$, using the current ring centre and radius at the step start for both endpoints. This fixes the geometry and isolates 8-second movement: the ring's own shrinkage and translation are not counted. We also retain the signed ring-edge distance $b_t=r_t-\lVert x_t-c_t\rVert$ in metres; the mean $b_0$ is 550.5 m, positive inside the ring and negative outside.

To make the dynamic-reference decomposition explicit, let $g_0=(c_t,r_t)$, $g_1=(c_{t+1},r_{t+1})$ and $Q(x,g)=\lVert x-c\rVert/r$, with $Q(x;c,r)\equiv Q(x,(c,r))$. For steps with valid ring geometry at both endpoints, the movement-only term fixes the step-start ring, $\Delta q_{\mathrm{movement}}=Q(x_1,g_0)-Q(x_0,g_0)$, and the total change relative to the evolving ring is $\Delta q_{\mathrm{total}}=Q(x_1,g_1)-Q(x_0,g_0)$. The ring term is not a single mechanism: it combines radius contraction and centre translation. Writing $c_0=c_t$, $r_0=r_t$, $c_1=c_{t+1}$ and $r_1=r_{t+1}$, the exact three-factor decomposition is
\begin{align}
\Delta q_{\mathrm{movement}}&=Q(x_1;c_0,r_0)-Q(x_0;c_0,r_0),\\
\Delta q_{\mathrm{contraction}}&=Q(x_1;c_0,r_1)-Q(x_1;c_0,r_0),\\
\Delta q_{\mathrm{translation}}&=Q(x_1;c_1,r_1)-Q(x_1;c_0,r_1),
\end{align}
which sums exactly to $\Delta q_{\mathrm{total}}$; the two-factor ring term is $\Delta q_{\mathrm{ring}}=\Delta q_{\mathrm{contraction}}+\Delta q_{\mathrm{translation}}$.

The order of the two-factor split is not identified by the geometry alone; the two-factor Shapley values average the forward and reverse attributions and preserve the three-factor signs (Supplementary Material, S6).

Of 2,058,207 valid steps, 1,797,132 (87.32\%) have a current ring centre; the remaining 261,075 occur before the first ring is revealed and are not interpolated. Early coverage is 83.58\%, while Mid, Late and Endgame are complete, so Early ring-conditioned results describe the post-reveal portion of that phase.

Within each phase, counting all ring-valid steps (stationary steps as non-inward), inward share rises from the core to the outside band. The outside-band values are 0.649, 0.706, 0.616 and 0.795 in Early, Mid, Late and Endgame, above the corresponding core-band values. During closing, the three-factor means are movement $-0.0103$, contraction $+0.0289$, translation $-0.0068$, and total $+0.0118$: radius contraction more than offsets the inward component of team movement, while centre translation offsets about one quarter of the contraction effect. The three-factor Shapley values are movement $-0.0072$, contraction $+0.0269$ and translation $-0.0080$, preserving the same signs. After closure, movement dominates ($-0.0056$) and the ring terms are negligible. Across closing steps, 31\%--40\% change sign between movement-only and total relative distance. Moving towards the current safe zone therefore does not guarantee an improved position relative to its evolving geometry.

\subsection{What survives a matched-step null?}
\label{subsec5-null}

Two null comparisons separate state composition from direction. The \emph{state-composition null} exchanges phase labels within fixed strata of ring band, closing, alive count, local density and displacement length. Direct standardisation gives the expected target-phase rate under those composition shifts, leaving a residual for other differences. The \emph{matched-step rotation null} preserves each real start, current-ring geometry and displacement length, draws four independent uniform directions, and retains endpoints inside the observed 46.875 m support. It therefore isolates directional excess from step length and start-cell geometry. This is a geometric benchmark: it enforces observed child-cell support, not terrain passability or path connectivity (Supplementary Material, S2). Main intervals resample whole games and recompute pooled real and null rates conditional on the fixed angle draws; convergence is assessed separately by increasing the angle count.

The composition null accounts for most of the Early-to-Late network change. Under the joint stratification, the composition component is $+0.1620$ for same-child (total $+0.1794$; 90.3\%), $+0.0719$ for same-parent (total $+0.0836$; 86.0\%), and $-0.1129$ for conditional child-change (total $-0.1274$; 88.6\%). The residual is small but positive and its interval excludes zero for all three. The dominant single block is \emph{displacement length}, which alone accounts for 91.9\%, 90.5\% and 89.7\% of the three changes. Ring geometry alone accounts for 14\%--28\%; survivor structure alone has the opposite sign. Inward is different: composition accounts for only 26.3\% ($+0.0140$ of $+0.0532$), leaving a residual of $+0.0392$ [0.0341, 0.0444].

The matched-step rotation null gives the complementary answer. Inward movement exceeds the null by +0.0770 [0.0761, 0.0780] overall, rising from +0.0641 in Early to +0.2462 [0.2400, 0.2524] in Endgame. Same-child, same-parent and conditional child-change remain within $0.0001$ of the null. Once step length and start-cell geometry are fixed, direction therefore adds little to local persistence but produces a clear inward excess. Support is high: 99.87\% of angle-step pairs fall inside observed child cells, and 97.44\% of accepted endpoints lie on observed directed child edges.

Decomposing the +0.0770 excess by transition class shows that it is not a composition effect. The null reproduces the observed class mix almost exactly (composition contribution $\approx 0.0000$); the full excess is within-class directional excess. Same-parent steps contribute +0.0573, one-hop +0.0188 and multi-hop +0.0009. Same-parent steps dominate because they are 87.5\% of the sample, although their conditional inward rate (0.556) is lower than one-hop (0.616) and multi-hop (0.612). The inward signal therefore operates within both regional holding and adjacent adjustment; it is not produced by a shift toward longer transitions.

Stable-roster subsets and alternative angle counts preserve the excess; a correlated-random-walk null gives $+0.0677$ overall and $+0.2377$ in Endgame; Olympus replicates $+0.0801$ with the same phase ordering; and team-equal weighting gives $+0.0740$ (Supplementary Material, S2 and S6).

\begin{table}[!t]
\caption{Null-model summary for the Early-to-Late change (Q1) and the overall real-minus-null contrast (Q2). Q1: reweighting; Q2: matched-step rotation null; 95\% game-cluster CIs.}
\label{tab:null}
\centering
\scriptsize
\setlength{\tabcolsep}{2.5pt}
\begin{tabularx}{\columnwidth}{@{}lrrrr@{}}
\toprule
Quantity & Total & Comp. & Resid. & Share \\
\midrule
Same child & +0.1794 & +0.1620 & +0.0174 & 90.3\% \\
Same parent & +0.0836 & +0.0719 & +0.0117 & 86.0\% \\
Child change & $-0.1274$ & $-0.1129$ & $-0.0146$ & 88.6\% \\
Inward & +0.0532 & +0.0140 & +0.0392 & 26.3\% \\
\midrule
Quantity & Real & Null & Diff. & 95\% CI \\
\midrule
Inward & 0.5636 & 0.4866 & +0.0770 & [0.0761, 0.0780] \\
\bottomrule
\end{tabularx}
\end{table}

The two nulls together distinguish persistence from direction. Parent and child persistence are organised mainly by displacement length and lattice geometry, whereas inward movement carries an additional directional signal that strengthens as the ring contracts.

\subsection{Stratification by build-period transition roles}
\label{subsec5-roles}

To test whether historical transition structure organises out-of-sample repositioning, we stratify Confirm-period multiscale persistence and inward excess by the Build-period transition roles defined in Section~\ref{subsec:roles}. Because these labels are defined only on Build-period transitions, the moderator predates the Confirm-period behaviour we evaluate. \textsc{Stable} regions ($n=20{,}824$) show the highest persistence at both scales; \textsc{Relay} regions ($n=38{,}904$) show the lowest same-parent and same-child persistence and the largest inward excess; \textsc{High-Flow} regions ($n=213{,}497$) hold at the parent level like \textsc{Stable} but adjust more at the child level and have a smaller inward excess (Table~\ref{tab:roles}).

Relative to \textsc{Stable}, \textsc{Relay} changes same-parent by $-0.101$ [$-0.119$, $-0.081$] and inward excess by $+0.043$ [$0.032$, $0.054$]. \textsc{High-Flow} changes same-parent by $-0.006$ [$-0.020$, $+0.011$], same-child by $-0.074$ [$-0.096$, $-0.048$], and inward excess by $+0.019$ [$0.010$, $0.027$]. Build-period transition structure therefore organises behaviour: \textsc{Stable} holds at both scales, \textsc{Relay} is transitional, and \textsc{High-Flow} combines regional holding with local adjustment; a parent-only account would merge \textsc{High-Flow} with \textsc{Stable}. The three roles cover 59.9\% of 455,835 Confirm ring-valid steps with an accepted rotation (59.9\% of the 435,215 moving steps); the rest are \textsc{Mixed} and \textsc{Unclassified}.

\begin{table}[!t]
\caption{Persistence and inward excess by historical transition role (Confirm-period ring-valid steps with at least one accepted rotation). Roles are Build-period labels. $n$ counts all such steps for persistence; $n_{\mathrm{mov}}$ counts moving steps for inward excess (real minus matched-step rotation null).}
\label{tab:roles}
\centering
\scriptsize
\setlength{\tabcolsep}{1.8pt}
\begin{tabular}{@{}lrrrrr@{}}
\toprule
Role & $n$ & $n_{\mathrm{mov}}$ & Same parent & Same child & Inward excess \\
\midrule
\textsc{Stable} & 20{,}824 & 20{,}179 & 0.901 & 0.739 & $+0.058$ [$0.051$, $0.067$] \\
\textsc{Relay} & 38{,}904 & 36{,}854 & 0.800 & 0.548 & $+0.101$ [$0.094$, $0.110$] \\
\textsc{High-Flow} & 213{,}497 & 203{,}874 & 0.895 & 0.665 & $+0.077$ [$0.075$, $0.080$] \\
\textsc{Mixed} & 54{,}965 & 51{,}892 & 0.886 & 0.689 & $+0.065$ [$0.059$, $0.072$] \\
\textsc{Unclassified} & 127{,}645 & 122{,}416 & 0.837 & 0.607 & $+0.078$ [$0.074$, $0.082$] \\
\bottomrule
\end{tabular}
\end{table}

\subsection{Multiscale movement decomposition}
\label{subsec5-multiscale}

Using the 961 canonical SP matches and 2,058,207 valid steps, we separate within-parent step displacement, boundary crossing, and cumulative versus net movement over continuous 32/64/96-second windows. These sampled states can miss intervening reversals.

\begin{figure*}[!t]
\centering
\includegraphics[width=.55\textwidth]{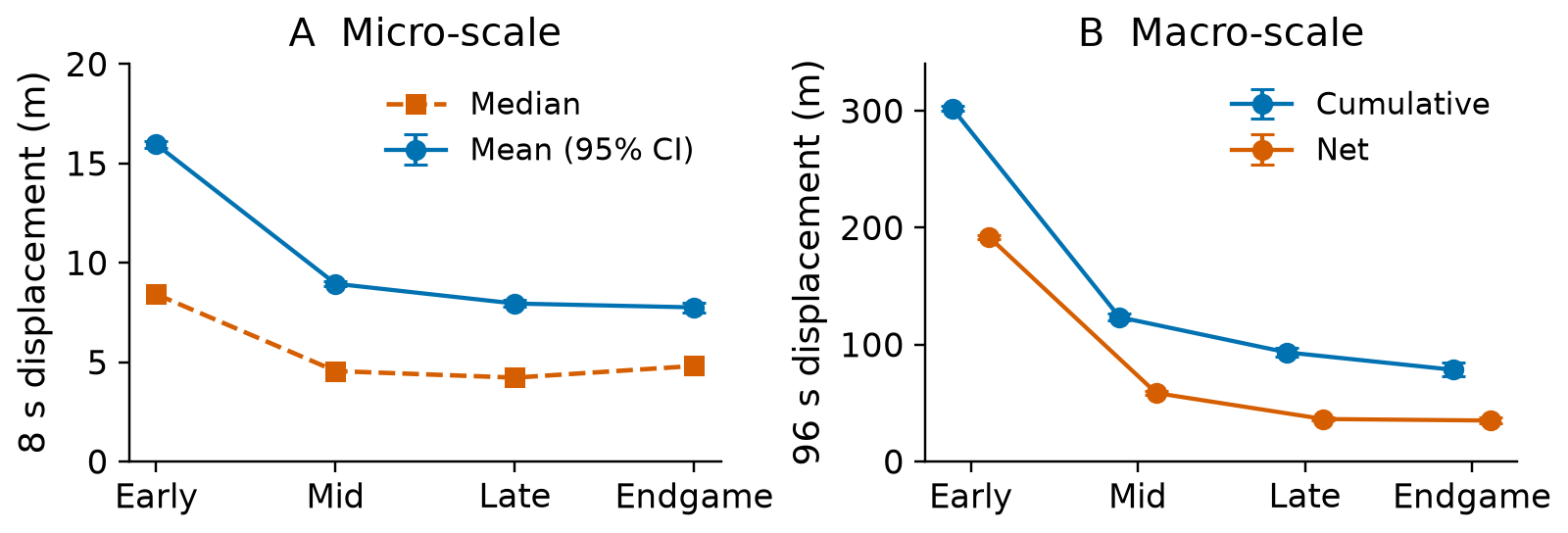}
\caption{Multiscale movement on canonical Storm Point replays. (A) Observed displacement for within-parent steps; means have 95\% game-cluster bootstrap intervals and medians are descriptive. (B) Cumulative observed and net endpoint displacement over 96-second windows, with game-cluster intervals. Intervals preserve all events from resampled games and recompute event-weighted means.}
\label{fig:multiscale}
\end{figure*}

Within-parent movement persists without boundary crossing (Figure~\ref{fig:multiscale}). Early within-parent step mean/median displacement is 15.95/8.41 m and Endgame 7.75/4.81 m; boundary crossing falls from 0.142 to 0.054. Over 96 seconds, Early cumulative/net displacement is 301.96/191.89 m versus 93.31/36.28 m in Late. This displacement-length structure underlies the composition null: parent persistence and physical adjustment are different scales, not opposites.

\begin{table}[!t]
\caption{Multiscale movement summary (all valid canonical SP steps). Persistence statistics condition on same-parent steps; cumulative and net displacement use continuous 96-second windows. All distances are in metres.}
\label{tab:multiscale}
\centering
\scriptsize
\setlength{\tabcolsep}{2pt}
\begin{tabularx}{\columnwidth}{@{}l*{6}{>{\centering\arraybackslash}X}@{}}
\toprule
Phase & Mean (m) & Median (m) & P90 (m) & Boundary & Cumul. (m) & Net (m) \\
\midrule
Early & 15.95 & 8.41 & 40.68 & 0.142 & 301.96 & 191.89 \\
Mid & 8.94 & 4.54 & 22.20 & 0.074 & 123.40 & 58.50 \\
Late & 7.94 & 4.22 & 19.81 & 0.059 & 93.31 & 36.28 \\
Endgame & 7.75 & 4.81 & 18.40 & 0.054 & 78.36 & 34.96 \\
\bottomrule
\end{tabularx}
\end{table}

Stable-roster sensitivity preserves the within-parent step means (15.73, 8.79, 7.76 and 7.63 m from Early to Endgame), so roster-driven centroid changes do not explain the pattern. Overlapping windows and survivor selection remain descriptive constraints.

\subsection{Local survivor concentration}
\label{subsec5-4}

The absolute local neighbour count falls from 9.30 other teams within 1,000 m in Early to 3.25 in Endgame, but the phase-aggregated local-neighbour share rises from 0.532 to 0.994--0.996. This share is $\bar d_{\mathrm{phase}}/(\bar A_{\mathrm{phase}}-1)$, where $\bar d$ is the mean number of other teams within 1,000 m and $\bar A$ is the mean number of surviving teams across team-frames. The shrinking survivor population is therefore highly concentrated at 1,000 m: local counts decline even as nearly all survivors share neighbours.

\begin{table}[!t]
\caption{Absolute local neighbour count and phase-aggregated local-neighbour share. Neighbour counts exclude the focal team; the share divides mean neighbour count by mean surviving teams minus one.}
\label{tab:density}
\centering
\scriptsize
\setlength{\tabcolsep}{4pt}
\begin{tabularx}{\columnwidth}{@{}lXrrr@{}}
\toprule
Phase & Frames & Alive & Near $\leq1$ km & Share \\
\midrule
Early & 1,596,038 & 18.49 & 9.30 & 0.532 \\
Mid & 363,652 & 12.84 & 11.79 & 0.995 \\
Late & 88,103 & 7.10 & 6.08 & 0.996 \\
Endgame & 31,794 & 4.27 & 3.25 & 0.994 \\
\bottomrule
\end{tabularx}
\end{table}

\section{Spatial Risk and Outcomes}
\label{sec6}

Sections~\ref{sec4} and~\ref{sec5} establish that teams adjust locally within persistent regions and move inward even when ring contraction offsets those gains. A natural downstream question is whether the intervening path traversed during these 32-second windows carries survival information beyond origin and destination states. The model is deliberately conditional on origin and destination states.

\subsection{Sampled transit-risk exposure}
\label{subsec6-1}

The source layer contains 513,110 SP+Olympus transitions; the main SP model uses 461,832 complete 32 s transitions from 240 canonical confirm matches. Risk maps are estimated on the build period and applied to confirm-period states. The main specification is a linear model of squad elimination in the subsequent 32 s window, $(t+32,t+64]$ s, on path risk, destination risk, origin HP, alive count, ring distance, outside-ring state and stage. Path risk averages the origin, +8, +16 and +24 second sampled positions, and destination risk is measured at the +32 s landmark. Coefficients are scaled per 10 risk units, yielding sampled transit-risk exposure across observed positions. The LPM yields percentage-point slopes; logit and cloglog average marginal effects are smaller ($+0.32$ to $+0.39$ pp for transit, $+0.98$ to $+1.00$ pp for destination; Supplementary Material, S1).

Separating path from destination exposure asks whether the intervening spatial environment carries information beyond the endpoint. The subsequent three-segment model further separates origin risk from the intermediate +8/+16/+24 second exposures.

\subsection{Effect magnitude and typical risk contrasts}
\label{subsec6-2}

In the main SP model, transit exposure is associated with subsequent squad elimination at +0.92 percentage points per +10 risk units (95\% game-cluster CI 0.59--1.26), and destination exposure at +1.11 pp (95\% CI 0.91--1.29). The observed elimination rate is 3.51\%. Effects are directionally consistent for new damage (+0.53 events per +10 transit risk) and arrival HP ($-0.51$).

Typical observed contrasts provide a more direct interpretation. Moving from the empirical transit-risk P25 (4.72) to P75 (9.19) corresponds to +0.41 pp (95\% CI 0.27--0.56), while the destination P25--P75 contrast is +0.57 pp (95\% CI 0.47--0.66). These are linear contrasts obtained by scaling the fitted model coefficients over the empirical risk quantiles.

\begin{table}[!t]
\caption{SP risk-model interpretation. The first block scales fitted coefficient intervals over empirical risk quantiles. The second block reports the stage-known three-segment model ($n=402{,}146$).}
\label{tab:risk-interpretation}
\centering
\scriptsize
\setlength{\tabcolsep}{3pt}
\begin{tabularx}{\columnwidth}{@{}lX>{\raggedright\arraybackslash}p{.30\columnwidth}Xl@{}}
\toprule
Component & Risk P25 / P50 / P75 & Death change per +10 risk & P25 $\to$ P75 contrast [95\% CI] \\
\midrule
Transit & 4.72 / 6.55 / 9.19 & +0.92 pp [0.59, 1.26] & +0.41 pp [0.27, 0.56] \\
Destination & 4.25 / 6.22 / 9.39 & +1.11 pp [0.91, 1.29] & +0.57 pp [0.47, 0.66] \\
\midrule
\multicolumn{4}{l}{Three-segment origin--transit--destination model} \\
Origin & --- & +0.15 pp [$-0.03$, $0.35$] & --- \\
Transit & --- & +0.81 pp [0.51, 1.12] & --- \\
Destination & --- & +1.13 pp [0.91, 1.34] & --- \\
\bottomrule
\end{tabularx}
\end{table}

\subsection{Origin--transit--destination decomposition}
\label{subsec6-3}

In the stage-known three-segment model ($n=402{,}146$), transit remains associated with subsequent squad elimination at +0.81 pp (95\% CI 0.51--1.12), destination at +1.13 pp (95\% CI 0.91--1.34), and origin is not significant once the other components are included (+0.15 pp, 95\% CI $-0.03$--$0.35$; Table~\ref{tab:risk-interpretation}). This distinct model specification shows that the intervening environment carries information beyond origin and destination: transit exposure is not merely a proxy for where a team began. Refitting the same 402,146 stage-known transitions with origin and destination terms only yields origin +0.47 pp and destination +1.45 pp. Adding transit reduces these to +0.15 and +1.13 pp while transit itself is +0.81 pp; the incremental $R^2$ is $1.3\times10^{-4}$. Transit exposure therefore carries information not captured by the endpoints; the small incremental $R^2$ reflects the rarity of elimination.

\subsection{Truncation and sensitivity}
\label{subsec6-4}

Results are conditional on survival to the +32 s landmark: 461,832 transitions have complete follow-up. The transit association is unchanged under the legacy outcome definition, two-way clustering and local-density adjustment (Supplementary Material, S6).

\section{Discussion}
\label{sec7}

Destinations favour connectivity and lower movement burden while accepting greater exposure and lower arrival HP; the trade-off is stable across closing states, a structural preference rather than ring-induced panic. Composition attributes most persistence change to displacement length and lattice geometry, whereas the rotation null isolates an inward component; \textsc{Relay} combines low persistence with high inward excess, and \textsc{High-Flow} separates from \textsc{Stable} only at the child scale. Ring contraction and translation can offset inward movement, so fixed-reference motion and evolving-ring change require separate measurement.

These gradients are consistent with an option-value account of professional rotation. High-flow parents are not safe destinations; they are junctions that preserve future ring reachability, rotation routes and information about neighbouring fights. Teams accept higher engagement exposure and lower arrival HP because connectivity is a real option, not because they undervalue safety. The same logic explains why parent-level holding and child-level adjustment diverge: \textsc{High-Flow} parents remain regionally stable while teams micro-rotate within buildings and high ground to manage sightlines.

\textsc{Relay} regions behave as transitional space: low persistence and high inward excess are what a staging area looks like when the next ring is known but the current position is not worth holding. A single rotation score would merge this behaviour with \textsc{Stable} holding and miss the distinction between staying because it is safe and staying because it is a hinge. For coaching review, the decomposition separates execution from geometry: a negative $\Delta q_{\mathrm{movement}}$ with a positive $\Delta q_{\mathrm{contraction}}$ is a ring-driven penalty, not a failed rotation; transit exposure audits the route rather than only its endpoints; and the $2.53\times$ closing departure hazard is a timing profile, not a delay label. For agent design, rewarding $-\Delta q_{\mathrm{total}}$ directly would send a negative signal in $31\%$--$40\%$ of closing steps; $\Delta q_{\mathrm{movement}}$ is the geometry-controlled action term, the matched-step null supplies its baseline, and the observed Flow/transit-risk gradients provide empirical priors for imitation or hierarchical policies. These are design implications, not demonstrated win-rate gains; censoring and public-information cleaning ($3.51\%$ vs.\ $4.42\%$; Known/Unknown by broadcast time) remain prerequisites.

\section{Limitations}
\label{sec8}

Replays provide 8-second states, so displacement can miss intermediate movement; team centroids also absorb split holds and single-player scouting, so child-level transitions mix micro-rotation with changes in squad spread. Build-period labels and value surfaces pool 46 builds across 2024--2026 and may smooth meta-shift effects (Supplementary Material, S3--S5). Facility presence is unverified for 27 of 34 layer types, and ring-conditioned metrics cover 1,797,132 of 2,058,207 steps (Early 83.58\%). The confirm layer is reused; spatial-value, destination and risk findings remain SP-only, and only Q2 replicates on Olympus. All reported associations are observational; unobserved ability, transport and team-composition states may induce route self-selection, and the risk model is not a forecasting benchmark.

\section{Conclusion}
\label{sec:conclusion}

This study disentangles three routinely conflated dimensions of battle-royale spatial play---regional persistence, directional repositioning, and relative spatial improvement. Persistence is organised by displacement length and lattice geometry, whereas inward movement carries an independent directional signal and ring contraction can reverse movement-only gains. These findings replicate on Olympus.

\section*{Declarations}

Code and anonymised summary data will be made available upon acceptance. Raw replays and map assets cannot be redistributed; the study uses archived telemetry, not private personally identifiable data. The authors declare no competing interests.

\footnotesize
\bibliographystyle{IEEEtran}
\bibliography{references_10p}

@inproceedings{port2025caldera,
  author = {Port, Emily and Jacobs, Christopher and Kider, Jr., Joseph T.},
  title = {Understanding Player Dynamics in Battle Royale Environments: A Data-Driven Analysis Using the {Caldera} Dataset},
  year = {2025},
  booktitle = {Proc. ACM SIGGRAPH Conf. Motion, Interaction and Games},
  pages = {1-11},
  publisher = {ACM},
  address = {New York, NY, USA},
}

@article{sagong2025hunter,
  author = {Sagong, Chaeyeon and Woo, Ji Young and Kim, Huy Kang},
  title = {Are you a Hunter or Camper? A phase-based framework for real-time survival prediction in battle royale using {FightScore} and {ActiveScore}},
  year = {2025},
  journal = {Entertainment Computing},
  volume = {55},
  pages = {101040},
  publisher = {Elsevier BV},
}

@inproceedings{drachen2014skill,
  author = {Drachen, Anders and Yancey, Matthew and Maguire, John and Chu, Derrek and Wang, Iris Yuhui and Mahlmann, Tobias and Schubert, Matthias and Klabajan, Diego},
  title = {Skill-based differences in spatio-temporal team behaviour in defence of the {Ancients} 2 ({DotA 2})},
  year = {2014},
  booktitle = {Proc. IEEE Games, Media, Entertainment Conf. (GEM)},
  pages = {1-8},
  publisher = {IEEE},
  address = {Piscataway, NJ, USA},
}

@inproceedings{drachen2009spatial,
  author = {Drachen, Anders and Canossa, Alessandro},
  title = {Analyzing spatial user behavior in computer games using geographic information systems},
  year = {2009},
  booktitle = {Proc. 13th Int. MindTrek Conf.},
  pages = {182-189},
  publisher = {ACM},
  address = {New York, NY, USA},
}

@article{rioult2014mining,
  author = {Rioult, François and Métivier, Jean-Philippe and Helleu, Boris and Scelles, Nicolas and Durand, Christophe},
  title = {Mining Tracks of Competitive Video Games},
  year = {2014},
  journal = {AASRI Procedia},
  volume = {8},
  pages = {82-87},
  publisher = {Elsevier BV},
}

@inproceedings{drachen2013spatial,
  author = {Drachen, Anders and Schubert, Matthias},
  title = {Spatial game analytics and visualization},
  year = {2013},
  booktitle = {Proc. IEEE Conf. Computational Intelligence in Games (CIG)},
  pages = {1-8},
  publisher = {IEEE},
  address = {Piscataway, NJ, USA},
}

@article{barthelemy2011spatial,
  author = {Barthélemy, Marc},
  title = {Spatial networks},
  year = {2011},
  journal = {Phys. Rep.},
  volume = {499},
  number = {1-3},
  pages = {1-101},
  publisher = {Elsevier BV},
}

@article{barbosa2018mobility,
  author = {Barbosa, Hugo and Barthelemy, Marc and Ghoshal, Gourab and James, Charlotte R. and Lenormand, Maxime and Louail, Thomas and Menezes, Ronaldo and Ramasco, José J. and Simini, Filippo and Tomasini, Marcello},
  title = {Human mobility: Models and applications},
  year = {2018},
  journal = {Phys. Rep.},
  volume = {734},
  pages = {1-74},
  publisher = {Elsevier BV},
}

@article{andersen1982counting,
  author = {Andersen, P. K. and Gill, R. D.},
  title = {Cox's Regression Model for Counting Processes: A Large Sample Study},
  year = {1982},
  journal = {Ann. Stat.},
  volume = {10},
  number = {4},
  pages = {1100-1120},
  publisher = {Institute of Mathematical Statistics},
}

@article{fine1999competing,
  author = {Fine, Jason P. and Gray, Robert J.},
  title = {A Proportional Hazards Model for the Subdistribution of a Competing Risk},
  year = {1999},
  journal = {J. Am. Stat. Assoc.},
  volume = {94},
  number = {446},
  pages = {496-509},
  publisher = {Informa UK Limited},
}

@article{cole2008ipcw,
  author = {Cole, S. R. and Hernán, M. A.},
  title = {Constructing Inverse Probability Weights for Marginal Structural Models},
  year = {2008},
  journal = {Am. J. Epidemiol.},
  volume = {168},
  number = {6},
  pages = {656-664},
  publisher = {Oxford University Press (OUP)},
}

@article{habaraduwa2025coordination,
  author = {Habaraduwa, Udesh and Blom, Paris Mavromoustakos and Wiltshire, Travis J.},
  title = {Implicit Coordination Dynamics: A Synchrony-Based Study on Team Positioning and Performance in Competitive {Dota 2}},
  year = {2025},
  journal = {IEEE Trans. Games},
  volume = {17},
  number = {2},
  pages = {442-450},
  publisher = {Institute of Electrical and Electronics Engineers (IEEE)},
}

@inproceedings{ahmad2019team,
  author = {Ahmad, Sabbir and Bryant, Andy and Kleinman, Erica and Teng, Zhaoqing and Nguyen, Truong-Huy D. and Seif El-Nasr, Magy},
  title = {Modeling Individual and Team Behavior through Spatio-temporal Analysis},
  year = {2019},
  booktitle = {Proc. Annu. Symp. Computer-Human Interaction in Play},
  pages = {601-612},
  publisher = {ACM},
  address = {New York, NY, USA},
}

@inproceedings{schubert2016encounter,
  author = {Schubert, Matthias and Drachen, Anders and Mahlmann, Tobias},
  title = {Esports Analytics Through Encounter Detection},
  year = {2016},
  booktitle = {Proc. 10th MIT Sloan Sports Analytics Conf.},
  address = {Boston, MA},
  pages = {1-18},
}

@article{leif2026expertise,
  author = {Leif, Sam A. and McCreery, Michael P. and Krach, S. Kathleen and Schrader, P. G. and Abarbanel, Brett},
  title = {Differentiating video game expertise using the {Model of Domain Learning}},
  year = {2026},
  journal = {Front. Educ.},
  volume = {11},
  pages = {1794086},
  publisher = {Frontiers Media SA},
}

@article{hojaji2026team,
  author = {Hojaji, Fazilat and McIlroy, Robert E. and Majeed, Bilal and Dupuy, Antoine and Toth, Adam J. and Campbell, Mark J.},
  title = {Understanding competitive skill in {League of Legends}: a team rank-based analysis of behaviour, communication, and spatial decision-making in {European} ranked play},
  year = {2026},
  journal = {Front. Sports Act. Living},
  volume = {8},
  pages = {1982844},
  publisher = {Frontiers Media SA},
}

@article{bonny2022collective,
  author = {Bonny, Justin W.},
  title = {Using Collective Metrics to Assess Team Dynamics and Performance in eSports},
  year = {2022},
  journal = {Int. J. Gaming Comput.-Mediat. Simul.},
  volume = {14},
  number = {1},
  pages = {1-13},
  publisher = {IGI Global Scientific Publishing},
}

@article{raetze2025teams,
  author = {Raetze, Sebastian and Staedter, Christian and Hüllmann, Joschka Andreas},
  title = {Taking aim at research on esports teams: a systematic literature review and cross-disciplinary future agenda},
  year = {2025},
  journal = {Team Perform. Manage.},
  volume = {31},
  number = {5-6},
  pages = {364-389},
  publisher = {Emerald},
}


\end{document}